\documentclass[11pt]{article}
\usepackage[preprint]{acl}
\usepackage{times}
\usepackage{latexsym}
\usepackage[T1]{fontenc}
\usepackage[utf8]{inputenc}
\usepackage{microtype}
\usepackage[noupquote]{inconsolata}
\usepackage{amsmath}
\usepackage{graphicx}
\usepackage{booktabs}
\usepackage{tabularx}
\usepackage{placeins}
\usepackage{xurl}

\newcommand{\taubench}{\ensuremath{\tau}-bench}
\newcommand{\tautwobench}{\ensuremath{\tau^2}-Bench}
\newcolumntype{L}{>{\raggedright\arraybackslash}X}

\title{When Tool-Using Agents Write After Verification}
\hypersetup{
  pdftitle={When Tool-Using Agents Write After Verification},
  pdfauthor={},
  pdfkeywords={tool-using agents, verification, context compaction, process evaluation}
}

\newcommand{\authororcid}[1]{{\normalfont\footnotesize\href{https://orcid.org/#1}{#1}}}
\newcommand{\sharedsecond}{\textsuperscript{\ensuremath{\dagger}}}

\author{%
  \begin{tabular}{@{}c@{\qquad}c@{\qquad}c@{}}
    Zehua Zhang\textsuperscript{*} & Han Zhang\sharedsecond & Shiyuan Wang\sharedsecond \\[-2pt]
    \authororcid{0009-0008-0725-9353} &
    \authororcid{0009-0008-3152-185X} &
    \authororcid{0000-0002-7348-147X} \\[2pt]
    Weilun Liu\sharedsecond & Yifan Yang\sharedsecond & Lanyu Li\sharedsecond \\[-2pt]
    \authororcid{0009-0005-9729-6817} &
    \authororcid{0009-0004-4899-0362} &
    \authororcid{0009-0005-3269-0848}
  \end{tabular}\\[4pt]
  {\normalfont\small Independent Researcher (all authors)}\\
  {\normalfont\small
   \textsuperscript{*} Correspondence to \href{mailto:zehua@umich.edu}{\nolinkurl{zehua@umich.edu}}}\\
  {\normalfont\small
   \ensuremath{\dagger} These authors contributed equally and share second authorship.}
}
\hypersetup{pdfauthor={Zehua Zhang, Han Zhang, Shiyuan Wang, Weilun Liu, Yifan Yang, Lanyu Li}}

\begin{document}
\maketitle

\begin{abstract}
Once the required evidence is available, a tool-using agent can keep checking, submit the wrong
update, or reach the target and fail to finish. We introduce a paired evaluation at the first
opportunity to write after verification. It scores the first decision and follows the same
continuations to their native environment outcome and strict completion. In a four-arm experiment
with 480 continuations from 40 retail and airline tasks and three models, we hold both lookup
results fixed and vary a completed-check cue and an explicit instruction to proceed. Under the
explicit instruction, the cue reduces visible repeats before writing by 0.80 per continuation and
raises correct first-action writes from 74/120 to 94/120. In a retrospective analysis, 19 of the 20
net additional correct first-action writes come from pairs where one run did not write immediately.
First-action writes that miss the target also rise from 6/120 to 18/120. The evaluation exposes
gains in write timing alongside errors in the updates chosen and failures after the target is
reached.
\end{abstract}

\section{Introduction}

A customer has confirmed a two-item exchange. The agent can see both product catalogs and the
variants needed to submit the order change. It may query the same catalogs again, submit an exchange
with the wrong variants, or apply the correct change and leave the workflow unfinished. The same
successful database outcome can follow an immediate exchange or a series of repeated lookups. Two
runs with the same first decision can also differ in whether they complete the exchange.

We evaluate agents at the first decision after the required evidence is available. Each paired
comparison starts with the same task, model, simulator state, and successful tool results. We record
whether the agent writes immediately, whether the write reaches the native target, and whether the
workflow ultimately completes. When a prompt changes the first decision, the paired trajectories
show whether it brings a write forward or changes the outcome of a write attempted immediately in
both runs.

\begin{itemize}
\item \textbf{An evaluation at a shared evidence checkpoint.} A three-way first-decision label
separates no write, a write that misses the target, and a write that reaches it. A paired transition
table decomposes the net change in correct first writes, and native scores follow each pair through
termination.
\item \textbf{A controlled test of completed-check cues.} A four-arm factorial holds both successful
lookups visible and crosses an itemized record of completed checks with an explicit instruction to
write once verification is complete.
\item \textbf{Evidence on when prompt gains persist.} We analyze the paired write decisions
retrospectively and apply the same event definitions to earlier retail, airline, and telecom traces.
The analysis identifies which apparent gains reflect earlier correct writes, which accompany
unsuccessful attempts, and which reach strict completion.
\end{itemize}

\section{Related Work}

Working-context studies trace failures to lost or distorted task state.
Folio \citep{ruan2026folio} records which history handles have been read, and ReFold
\citep{su2026refold} preserves access to underlying observations.
CompAct-Bench \citep{chen2026compactbench} inserts compaction boundaries into successful trajectories
to study downstream errors.
\citet{liu2026compression} measures recovery work after compression, and
\citet{satish2026tokens} study how the timing and depth of compression change execution costs.
With the same candidate facts in both layouts, \citet{zhang2026stategrouped} find that grouping
checklist entries by task state reduces exact rereads of cleared pages in batch verification.
We use a fixed post-lookup starting state to measure decisions when the required payloads are available.

\citet{zhang2026taskstate} compare ways to present task state and ways to enforce it, including
checklists, per-turn directives, and execution gates.
HSC-Bench \citep{li2026takeover} measures evidence recovery and continuing work across agent handoffs.
We vary a textual cue and the rule for proceeding within matched continuations, then trace changes in
write timing, target attainment, and completion.

Using source-linked score records, \citet{zhang2026transfer} examine how a trained policy's score and
its advantage over a comparator change across evaluation harnesses.
At the trajectory level, AgentProcessBench \citep{fan2026process} annotates the quality of individual
actions along tool-use trajectories.
Selective classification \citep{geifman2017selective} tracks the error incurred on cases a system
chooses to answer.
Our decision label has a similar distinction between acting and waiting, with the added possibility
of writing later and changing the environment.
We derive the labels and subsequent outcomes from tool events and native evaluators in
\taubench{} \citep{yao2024taubench} and \tautwobench{} \citep{barres2025tautwobench}.

\section{Evaluation}

\subsection{What We Measure}

A \textbf{write} is an attempted invocation of a state-changing tool. An \textbf{applied write} is
one the environment carries out. Both required queries are complete when each designated, in-scope
lookup has returned successfully. Our main experiment begins there, with both results still visible
and the update pending. Earlier continuations begin with one successful lookup. We locate the first
action after the second result in those traces and separately record runs that write before both
reads, never obtain both results, or obtain the second result on the last allowed action.
Table~\ref{tab:measures} summarizes the measures.

\begin{table*}[t]
  \centering
  \begin{tabularx}{\linewidth}{@{}>{\raggedright\arraybackslash}p{.21\textwidth}L>{\raggedright\arraybackslash}p{.24\textwidth}@{}}
    \toprule
    Measure & Event scored & Denominator \\
    \midrule
    Visible repeats before writing & A successful scoped lookup returns the same result version already visible before the call. Stop counting at the first write attempt or at termination. & All scored continuations when reporting a mean \\
    First decision after both reads & No write, write misses the native target, or write reaches it immediately. Invalid or incomplete outputs with no dispatched write count as no write. A rejected write counts as a miss. & All continuations at the common two-read fork \\
    Native success at termination & The final state meets the benchmark's database or environment criteria within the action limit. & All scored continuations \\
    Strict completion & The run reaches the native target, obtains the required evidence before writing, satisfies the workflow's action constraints, and explicitly finishes. & All scored continuations \\
    \bottomrule
  \end{tabularx}
  \caption{Measures used at the common two-read fork and at termination. For multi-step telecom
  repairs, we record initiation and application after the reads separately from reaching the final
  target.}
  \label{tab:measures}
\end{table*}

A correct first write is a write on the first action after both reads that reaches the native
target. We count misses on that action over all continuations and, descriptively, over writes
attempted on that action. The cue can change which runs enter the latter denominator. A missed write
may be rejected or may apply an incorrect change. We use the native tool record to distinguish these
outcomes. Offline controls confirm that the strict evaluator catches omitted lookups even when a
reference write puts the database in the target state.

\subsection{Comparing Paired Decisions}

For each rule, we pair the cue and control runs by task and model. We denote the count of pairs with
control outcome $a$ and cue outcome $b$ by $n_{a,b}$, using \emph{no write}, \emph{miss}, and
\emph{hit} for the three outcomes. The cue-minus-control count of correct first writes is the sum of
two terms.

\[
\begin{aligned}
\Delta\mathrm{Hit} ={}&
  \bigl(n_{\mathrm{no\ write},\,\mathrm{hit}} - n_{\mathrm{hit},\,\mathrm{no\ write}}\bigr) \\
 &{}+ \bigl(n_{\mathrm{miss},\,\mathrm{hit}} - n_{\mathrm{hit},\,\mathrm{miss}}\bigr).
\end{aligned}
\]

The first term counts net switches between no immediate write and a correct immediate write. The
second counts net switches in target attainment among pairs that write immediately in both runs. For
every cell we also count the native successes and strict completions in each arm. The decomposition
describes the observed pairs. The transition groups are defined by both realized decisions.

\subsection{Controlled Experiment After Both Lookups}

We use 40 held-out tasks. The 20 retail tasks are confirmed two-item exchanges from unused orders
and catalog pairs. The catalog pairs within this cohort are disjoint. The 20 airline tasks are
confirmed round-trip changes from distinct customers, bookings, and airport pairs outside the
earlier airline cohort. The reference update passes the native evaluator in every case, and the
initial state fails it. The harness executes both successful native lookups and forks the four arms
immediately before the first model action. All arms share the raw results and tools, the 800-token
compaction trigger, a 32,768-token provider input cap, an eight-action horizon, and a 128-token
client-side progress slot.

The base rule instructs agents to reuse successful visible results that match the required scope.
Its extension adds one sentence, ``When both required results are visible and valid, apply the
confirmed update next.'' We run each rule with and without a cue declaring which required lookups
have already succeeded and showing their result versions. GPT-6 Luna, Claude Haiku 5.5, and
Qwen3.6-35B-A3B each run all four conditions. This gives 120 task--model pairs for a cue comparison
within each rule and 480 continuations
overall.\footnote{\href{https://huggingface.co/Qwen/Qwen3.6-35B-A3B}{Qwen model card}.}

The frozen plan prespecifies two outcomes, visible repeats before the first write attempt and a
correct first write. For each outcome it tests the cue effect under the extended rule and the
interaction, defined as the cue effect under the extended rule minus that under the original rule.
We average the three model differences within each task and give equal weight to the 40 tasks. We
use 10,000 task bootstrap draws stratified by workflow for 95\% intervals and apply Holm correction
\citep{holm1979} to the four task-level sign-flip tests. Half a repeat per continuation serves as a
practical reference. Native success and strict completion are secondary outcomes. We construct the
transition tables and analyze missed first writes retrospectively.

\subsection{Applying the Measures to Earlier Traces}

The retrospective profile covers 1,920 recorded continuations, including the 480 two-read
continuations. The earlier set contains 720 retail and telecom factorial runs, 144 retail
compaction-policy runs, 288 retail reuse-factorial runs, two batches of 128 airline runs on the same
16 tasks, and 32 telecom runs scored at two action cutoffs. Each earlier batch retains its original
arms and denominators. Evidence acquisition in those runs happens after treatment assignment, so
comparisons at the recovered checkpoint describe the realized trajectories.
Appendix~\ref{app:earlier-protocols} details the earlier protocols and their original outcomes.
Appendix~\ref{app:reproducibility} describes how to reproduce the analysis.

\section{Results}

\subsection{The Cue Reduces Repeats and Increases Correct First Writes}

\begin{figure*}[t]
  \centering
  \includegraphics[width=\textwidth]{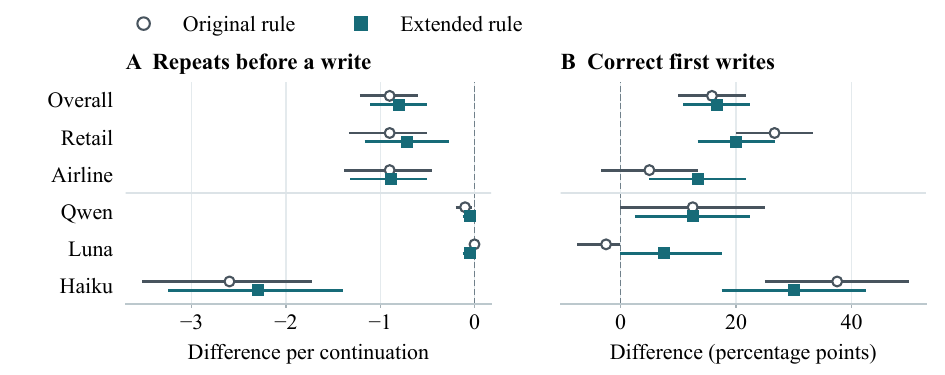}
  \caption{Cue minus control at the two-read fork. Bars are 95\% task-bootstrap intervals. Model and
  workflow subsets are descriptive.}
  \label{fig:cue-effects}
\end{figure*}

Under the extended rule, adding the cue reduces visible repeats before the first write attempt by
\textbf{0.80 per continuation} (95\% CI [0.51, 1.11] fewer) and increases correct first writes by
\textbf{16.7 percentage points} (95\% CI [10.8, 22.5]). Both prespecified effects have Holm-adjusted
\emph{p} = 0.0004. The rule-by-cue interaction is +0.10 repeats (95\% CI [\textminus{}0.23, 0.47])
and +0.8 points for correct first writes (95\% CI [\textminus{}5.8, 7.5]), with adjusted \emph{p} =
1.00 for each. Under the original rule the descriptive cue estimates are 0.90 fewer repeats and 15.8
points more correct first writes. Table~\ref{tab:factorial-outcomes} reports the arm counts, and
Figure~\ref{fig:cue-effects} shows the paired cue effects.

\begin{table*}[t]
  \centering
  \begin{tabular}{@{}llcrrrrr@{}}
    \toprule
    & & & \multicolumn{3}{c}{First decision} & & \\
    \cmidrule(lr){4-6}
    Rule & Cue & \shortstack{Visible repeats\\before write} & No write & Miss & Hit
         & \shortstack{Native\\success} & \shortstack{Strict\\completion} \\
    \midrule
    Original & Absent & 122 & 43 & 3 & 74 & 87 & 62 \\
    Original & Present & 14 & 13 & 14 & 93 & 96 & 70 \\
    Extended & Absent & 108 & 40 & 6 & 74 & 91 & 67 \\
    Extended & Present & 12 & 8 & 18 & 94 & 100 & 77 \\
    \bottomrule
  \end{tabular}
  \caption{Each arm has 120 continuations. The first-decision columns partition each arm. Visible
  repeats count tool calls, and the two rightmost columns count continuations that pass at
  termination.}
  \label{tab:factorial-outcomes}
\end{table*}

Haiku accounts for 92 of the 96 fewer pre-write repeats under the extended rule. Correct first
writes rise from 2/40 to 14/40 in Haiku, from 35/40 to 40/40 in Qwen, and from 37/40 to 40/40 in
Luna. An immediate write shortens the time available for pre-write repeats. Visible repeats across
the full trajectory also fall, from 186 to 36.

\subsection{Where the Additional Correct Writes Come From}

Adding the cue under the original rule yields 19 additional correct first writes. Net switches
between no write and a correct write contribute +20, and switches among pairs that write immediately
in both arms contribute \textminus{}1. With the extended rule, the corresponding contributions are
+19 and +1, for a net gain of 20. In that comparison, the cue raises first-action write attempts
from 80/120 to 112/120. The difference in attempts by the eighth action is smaller, at 108/120
versus 120/120. Table~\ref{tab:first-decision-transitions} shows the transitions under the extended
rule.

\begin{table}[t]
  \centering
  \begin{tabular}{@{}lrrr@{}}
    \toprule
    & \multicolumn{3}{c}{With cue} \\
    \cmidrule(l){2-4}
    Rule alone & No write & Miss & Hit \\
    \midrule
    No write & 7 & 14 & 19 \\
    Miss & 1 & 4 & 1 \\
    Hit & 0 & 0 & 74 \\
    \bottomrule
  \end{tabular}
  \caption{First-decision transitions for 120 matched task--model pairs under the extended rule. Rows
  are controls and columns are cued continuations.}
  \label{tab:first-decision-transitions}
\end{table}

Of the 19 pairs that switch from no immediate write to an immediate hit, 13 control runs reach the
target later. All 19 cued runs reach it, and strict completion rises from 8 to 14 in this cell.
Another 14 pairs switch from no immediate write to an immediate miss. All are Haiku airline runs. In
11 of these the environment applies an incorrect update, and in three it rejects the call. Two
control runs in this cell succeed by termination, compared with zero cued runs. Across all 120
pairs, the cue increases first writes that miss the target from 6/120 to 18/120, a difference of
\textbf{+10.0 points} (exploratory 95\% CI [5.8, 13.3]). Among first writes actually attempted, the
miss rate is 6/80 (7.5\%) with the rule alone and 18/112 (16.1\%) with the cue.

Across the extended-rule arms, native success rises from 91/120 to 100/120 and strict completion
from 67/120 to 77/120. At least one write is applied and the terminal state remains incorrect in
15/120 and 19/120 runs, respectively. In the extended-rule-plus-cue arm, 18 of the 100
target-reaching runs lack an explicit finish, and five finish but fail another strict criterion.
Qwen reaches the target on the first action in all 20 airline runs in that arm, and five complete
strictly. Twelve produce an invalid later action and three exhaust a response's output budget.

\subsection{Earlier Trajectories Reveal Different Points of Failure}

In the earlier retail experiment with a shared reuse rule, both arms query the remaining catalog
first in 72/72 runs. After the second result, first writes that reach the target rise from 40/72 to
58/72 with the cue, and strict completion rises from 55/72 to 69/72. In the earlier compacted
airline batch with a shared reuse rule, correct first lookups rise from 20/32 to 30/32. After both
results arrive, correct first writes are 18/32 and 17/32, and strict completions are 22/32 and
21/32. The gains occur at different stages in the two workflows.

In telecom, 432/480 continuations obtain both required results. Of those, 316 never attempt a write.
In the 32 longer diagnostic traces, moving from the eight-action cutoff to the sixteen-action cutoff
yields six additional applied repairs after both reads and five additional native successes. Three
runs eventually complete strictly. Initiating a repair and completing it are distinct milestones in
this multi-step workflow.

\FloatBarrier

\section{Discussion}

The common two-read fork removes the need for the cue to acquire or restore either required result.
Its effect under the explicit execution rule therefore concerns behavior with those results already
available. Most of the increase in correct first writes comes from pairs that switch to writing
immediately. Some controls in those pairs reach the target later. Under the same cue, a subset of
Haiku airline runs also takes an unsuccessful earlier action. These outcomes explain why a reduction
in repeated reads can coexist with more missed first writes.

The downstream diagnosis matters for comparing interventions. A model that keeps checking after both
reads presents a different problem from one that writes the wrong update or one that reaches the
target and fails to finish. Native success and strict completion quantify the latter gap. The paired
first-decision table shows which gains and losses a terminal score combines.

\section{Conclusion}

A shared evidence checkpoint makes it possible to evaluate a tool-using agent's first write decision
and trace its consequences through termination. In the tested tasks, completed-check cues reduce
visible repeats and move some correct writes earlier. They also increase missed first writes in the
same controlled comparison. Evaluating the first decision together with native success and strict
completion shows where a prompt changes execution and where errors remain.

\section*{Limitations}

The controlled comparison tests the complete cue, which declares verification complete and lists the
source identifiers and version fingerprints. A cue that declares completion in aggregate, using the
same position, token allowance, and execution instruction, would isolate the contribution of the
itemized fields. Conditional comparisons of actual writers and of earlier runs that reach the
checkpoint are sensitive to which runs enter those groups.

The two-read experiment uses a clean scripted prefix on confirmed two-item exchanges and round-trip
changes. A longer agent-generated history may change the next decision. The new retail cohort holds
out orders and catalog pairs while drawing from the same pool of public catalogs. The original
retail orders share some catalogs, and the two earlier airline batches use the same 16 cases. The
telecom result concerns selected No-User tickets and a strict scorer that checks allowed reference
repairs.

We test three model snapshots at the two-read fork. The repeat reduction and the new
missed-first-write cases are concentrated in particular model and workflow combinations. Token
matching uses a client-side tokenizer, and real systems may need to refresh observations after
external state changes. The two telecom action limits score prefixes of the same trajectories.

\bibliography{references}

\appendix

\counterwithin{table}{section}
\counterwithin{figure}{section}
\renewcommand{\theHtable}{\thesection.\arabic{table}}
\renewcommand{\theHfigure}{\thesection.\arabic{figure}}

\section{Pending Status, Presentation, and Billing}
\label{app:progress-billing}

\subsection{Pending Verification and the Presentation of Progress}

\begin{figure*}[t]
  \centering
  \includegraphics[width=\textwidth]{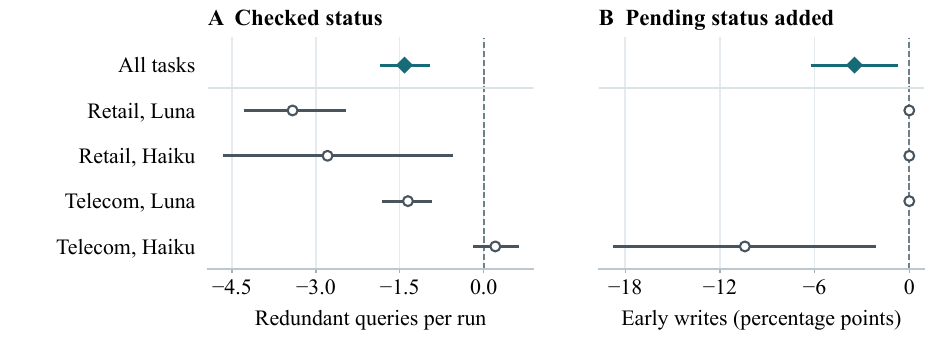}
  \caption{Points are task-paired differences and lines are 95\% task-bootstrap intervals. Lower
  values correspond to fewer redundant queries or premature writes.}
  \label{fig:verification-effects}
\end{figure*}

Adding pending status changes premature writes from 5/144 to 0/144. The estimated effect is
\textbf{\textminus{}3.5 percentage points} (95\% CI [\textminus{}6.3, \textminus{}0.7],
Holm-adjusted \emph{p} = 0.0625). The reduction is smaller than the pre-specified 10-point target
and arises from five underlying tasks. The interval comes from the unadjusted bootstrap and the
\emph{p}-value comes from the task-level sign-flip test with correction. Strict completion differs
by \textminus{}0.7 points (95\% CI [\textminus{}4.9, 3.5]) between both statuses and checked status
alone. Table~\ref{tab:progress-conditions} gives the arm counts, and
Figure~\ref{fig:verification-effects} shows the paired contrasts.

All five avoided premature writes occur in Haiku telecom runs. There, the number of continuations
with zero write attempts rises from 33/48 to 39/48, and strict completion is 0/48 in both
conditions. The lower premature-write rate accompanies a lower rate of reaching a write.

\begin{table*}[t]
  \centering
  \begin{tabular}{@{}lrrrr@{}}
    \toprule
    & \multicolumn{2}{c}{Retail} & \multicolumn{2}{c}{Telecom} \\
    \cmidrule(lr){2-3}\cmidrule(l){4-5}
    Progress shown & Strict & Redundant queries & Strict & Redundant queries \\
    \midrule
    Common instructions & 19/48 & 222 & 0/96 & 473 \\
    Checked & 34/48 & 73 & 1/96 & 418 \\
    Pending & 20/48 & 229 & 0/96 & 479 \\
    Checked and pending fields & 33/48 & 70 & 1/96 & 420 \\
    Checked and pending in prose & 43/48 & 14 & 0/96 & 408 \\
    \bottomrule
  \end{tabular}
  \caption{Strict completion and redundant query counts for the five matched progress conditions.}
  \label{tab:progress-conditions}
\end{table*}

In retail, the fixed prose summary yields \textbf{1.17 fewer redundant queries per continuation}
(95\% CI [0.56, 1.85] fewer) and \textbf{20.8 points more strict completions} (95\% CI [8.3, 33.3])
than the structured fields. Both representations expose the same checked and pending information.
The comparison identifies a performance difference between these two renderings under the common
token allowance.

\subsection{Retail Strategy and Billing Comparisons}

On the same 12 retail orders we run 144 additional continuations. This experiment compares immediate
compaction at 800 tokens with both status fields, immediate compaction at 960 tokens with the common
instructions, and compaction at 800 tokens delayed by one request after a triggering catalog read.
Each policy decides when to compact from the observed tool tail, including at the first shared
lookup. The 800-token progress policy displays itemized status once the first compaction has
occurred. The comparison estimates the consequences of each complete policy, including any changes
in the placement of observations. Table~\ref{tab:retail-billing} reports the arm counts.

\begin{table}[t]
  \centering
  \begin{tabularx}{\linewidth}{@{}Lrrr@{}}
    \toprule
    & \multicolumn{2}{c}{Strict completion} & \\
    \cmidrule(lr){2-3}
    Policy & Luna & Haiku & \shortstack{Redundant\\queries} \\
    \midrule
    Immediate 800 with both statuses & 19/24 & 14/24 & 76 \\
    Immediate 960 & 22/24 & 10/24 & 163 \\
    Delayed 800 & 23/24 & 9/24 & 112 \\
    \bottomrule
  \end{tabularx}
  \caption{Naturally triggered policies on the same orders and starting states. The redundant query
  column totals the two models.}
  \label{tab:retail-billing}
\end{table}

All 48 runs per policy obtain both required catalogs. Immediate 800 with status has 1.81 fewer
redundant queries per continuation than immediate 960 (95\% CI [1.04, 2.58] fewer). The pooled
strict completion difference is +2.1 points (95\% CI [\textminus{}8.3, 12.5]), satisfying the
pre-specified \textminus{}10-point criterion for this comparison. Its total cost is 23.8\% lower in
the 27 pairs that both complete strictly. The corresponding cost reduction against delayed 800 is
18.1\% over 26 jointly strict pairs, with a strict completion interval reaching \textminus{}10.4
points. Luna has its highest strict completion with delayed 800. Haiku has its highest with
immediate 800 and status.

Within the main retail comparison, checked status lowers the total bill by 30.8\% among the 19
jointly strict pairs. All billed retail runs in that contrast show a similar aggregate reduction. In
telecom, the corresponding all-run bill increases by 3.5\% despite a pooled reduction in redundant
queries. The jointly strict cost estimates describe executions with comparable observed completion,
while the all-run totals include failed executions.

\subsection{Airline Billing}

Total bills with the cue are 37.6\% lower under compaction and 58.9\% lower with full history. In
the pairs where both continuations complete strictly, the observed reductions are 32.1\% across 14
compacted pairs and 26.6\% across five full-history pairs.

\section{Telecom Trajectories at Two Action Limits}
\label{app:telecom-horizon}

In the original 480 continuations, 108 obtain both sources and get a repair action applied. All 11
official successes occur within those 108. Of the 432 runs that obtain both sources, 316 never
attempt any write. The official target is reached in 0/140 runs on cases whose reference path uses
all eight actions and in 11/340 on cases with a shorter path. An absent finish is the sole failure
in eight official successes. Haiku ends 49 runs with invalid tool actions, including 48 calls to the
unavailable \nolinkurl{check_airplane_mode_placeholder}. Checked status reduces redundant queries
for Luna by 1.35 per continuation (95\% CI [0.92, 1.81] fewer), and the Haiku estimate is 0.21 more
(95\% CI [\textminus{}0.19, 0.63]). Resetting the count after an applied write gives 457 repeats
without the cue and 397 with it.

We draw eight of the original telecom cases using a fixed seed and stratify by reference path
length. Four require eight actions, including the missing lookup and finish, and four require six or
seven. Within each length group, two are line-first and two are device-first. We run each task and
model with both history policies under the completed-only cue and a shared 32,768-token input cap.
The simulated phone numbers are masked uniformly. We run up to sixteen actions without stating the
horizon in the prompt, then score the same traces at eight and sixteen actions. This keeps the
initial decisions fixed. Table~\ref{tab:telecom-horizon} shows the two cutoffs.

\begin{table*}[t]
  \centering
  \begin{tabular}{@{}lrrrrrrr@{}}
    \toprule
    & & & \multicolumn{2}{c}{Repair after both checks} & & & \\
    \cmidrule(lr){4-5}
    History & \shortstack{Action\\limit} & \shortstack{Both\\checks} & Attempted & Applied
            & \shortstack{Official\\target} & \shortstack{Explicit\\finish} & \shortstack{Strict\\completion} \\
    \midrule
    Compacted & 8 & 12/16 & 3/16 & 3/16 & 0/16 & 0/16 & 0/16 \\
    Compacted & 16 & 13/16 & 6/16 & 6/16 & 1/16 & 1/16 & 0/16 \\
    Full & 8 & 15/16 & 7/16 & 7/16 & 0/16 & 0/16 & 0/16 \\
    Full & 16 & 15/16 & 10/16 & 10/16 & 4/16 & 4/16 & 3/16 \\
    \bottomrule
  \end{tabular}
  \caption{Each history policy has 16 continuations. Its eight-action and sixteen-action scores come
  from the same 16 traces.}
  \label{tab:telecom-horizon}
\end{table*}

The extra actions yield six applied repairs after both checks and five additional official
successes. Four successes use full history and four occur on reference paths shorter than eight
actions. Strict completion reaches 3/32.

\section{Airline Empty-Slot Control}
\label{app:airline-empty}

\begin{table*}[t]
  \centering
  \begin{tabular}{@{}llrrrrr@{}}
    \toprule
    History & Cue & \shortstack{Missing leg\\searched first} & \shortstack{Both legs\\checked}
            & \shortstack{Redundant\\queries} & \shortstack{Official\\target} & \shortstack{Strict\\completion} \\
    \midrule
    Compacted & Absent & 16/32 & 32/32 & 102 & 17/32 & 15/32 \\
    Compacted & Present & 32/32 & 32/32 & 12 & 22/32 & 19/32 \\
    Full & Absent & 23/32 & 27/32 & 122 & 9/32 & 8/32 \\
    Full & Present & 32/32 & 32/32 & 1 & 20/32 & 20/32 \\
    \bottomrule
  \end{tabular}
  \caption{Redundant queries are total counts for 32 airline continuations in each arm.}
  \label{tab:airline-empty}
\end{table*}

Without a cue, five compacted and 14 full-history continuations never attempt an update. All
attempted updates follow both lookups. The descriptive strict completion gain is +12.5 points under
compaction (95\% CI [\textminus{}3.1, 31.3]) and +37.5 with full history (95\% CI [25.0, 50.0]).
With full history, Luna improves from 3/16 to 15/16 strict completions and Haiku has 5/16 in both
arms. Table~\ref{tab:airline-empty} reports the arm counts.

\section{Earlier Experimental Protocols and Results}
\label{app:earlier-protocols}

\subsection{Retail and Telecom Verification Factorial}

\subsubsection*{Tasks and Cases}

\textbf{Retail.} The task is to exchange two distinct items on an authenticated order after
receiving user confirmation. Each replacement must be checked against the live catalog for its
product. The official evaluator verifies the final database state. We retain 12 order IDs held out
from the earlier experiments, drawn from 11 upstream training tasks and one upstream test task. Each
order shares at least one catalog with the development runs. The two starting states come from
replaying the successful lookup of either catalog, with the shorter and longer sources providing the
two possible
orders.\footnote{\href{https://github.com/sierra-research/tau-bench/tree/59a200c6d575d595120f1cb70fea53cef0632f6b}{Pinned
\taubench{} implementation}.}

\textbf{Telecom.} The task is to resolve a fixed support ticket in the simulated No-User
configuration. The two required sources are the authorized account line and the device's current
network status. Device and account mutations can both be needed to complete a repair. We screen 114
public tasks and retain 24 distinct fault combinations with independent terminal assertions and an
offline reference path that fits the call budget. They comprise 19 mobile data tasks and five
multimedia messaging tasks. The harness shares the approved line and fixed auxiliary diagnostics
across all conditions. The two starting states begin just after a successful read of either required
source.\footnote{\href{https://github.com/sierra-research/tau2-bench/releases/tag/v0.1.3}{Pinned
\tautwobench{} release}.}

For each task and starting state, the harness forks the same environment and successful first read
into every condition. The model selects subsequent actions. We use GPT-6 Luna
(\nolinkurl{openai/gpt-6-luna-20260922}) and Claude Haiku 5.5
(\nolinkurl{anthropic/claude-haiku-5.5-20261007}) at fixed provider endpoints. The five conditions
yield 720 continuations from 36 tasks, two starting states, and two models. We randomize condition
order within the paired blocks. A separate 28-continuation Haiku development replication used seven
previously studied retail orders before the formal run.

\subsubsection*{History and Cue Conditions}

In the main experiment, the harness compacts the tool tail at the common fork. Later compactions
occur when the visible tool tail exceeds 800 tokens. The full payloads for acquired required sources
remain visible in the recent tool tail or the retained evidence block, including the variant records
used for retail writes. Other tool events can leave the displayed tail at compaction. Each model
request selects one tool action, and each continuation has a budget of eight model calls. The
scripted initial lookup precedes this budget.

All conditions identify the required source scope and instruct the agent to check those sources
before writing. A check counts as complete when the designated in-scope tool call successfully
returns its result. The harness records the source and a short fingerprint of the returned version.
The cue therefore records evidence acquisition. The agent's choice of update is scored separately
against the terminal state and the execution path. Pending status lists sources whose required
lookups remain outstanding. The reference write and terminal score remain in the evaluator. All
conditions expose the same write tools, so an early attempt is observable even when the environment
rejects it.

\noindent\textbf{F00} Common instructions and evidence.

\noindent\textbf{F10} Completed source checks and their version fingerprints.

\noindent\textbf{F01} Outstanding source checks.

\noindent\textbf{F11} Completed and outstanding source checks.

\noindent\textbf{Prose} A fixed natural-language rendering of the F11 source checks and versions.

The progress block contributes 128 tokens under the client-side \nolinkurl{o200k_base} tokenizer.
Each condition uses formatting padding to match that allowance on the same tool trajectory. The
prose condition is generated by a deterministic template. With a fixed and visible set of required
sources, checked and pending sets are logical complements. The comparison therefore concerns the
effect of explicitly presenting each status. Replay checks compare the available evidence and the
input accounting under a common tool path.

\subsubsection*{Outcomes and Planned Tests}

The primary measure in the original factorial counts exact repeats per continuation. In retail, a
repeat returns a previously observed source and payload version. In telecom, repeated successful
calls match on tool name, arguments, and returned content. The count includes repeats of the shared
initial lookup and can include auxiliary telecom results subsequently removed from the tool tail. We
replay the actual input before each call in the completed-status contrast and recount repeats whose
matching result is visible. A stricter recount also requires an observation of that result since the
last applied write, allowing a state change to justify a fresh read. These two recounts are
sensitivity analyses. We separately measure acquisition of both sources, write initiation, and write
attempts before acquiring both sources. The premature-write rate uses every scored continuation as
its denominator.

We report official terminal success and strict completion. Strict completion requires the official
target, required evidence before writes, valid execution within the authorized scope, and an
explicit finish. The strict telecom score also checks applied write actions against the allowed
reference actions. For both workflows, offline controls omit each required lookup and then supply
the correct reference write. The official terminal check can still pass, while the strict evaluator
detects the missing verification. Billing uses the provider receipts for all attempted
continuations. A supplementary cost comparison uses pairs in which both conditions complete
strictly.

The two pre-specified tests compare F10 with F00 on redundant queries and F11 with F10 on premature
writes. For each contrast we average paired differences over the two starting states and models
within the underlying task. The pooled estimate gives equal weight to the 36 tasks. We report 95\%
percentile intervals from 10,000 task bootstrap draws stratified by workflow. We use two-sided
task-level sign-flip tests with Holm correction \citep{holm1979} across the two primary contrasts. The practical
target magnitudes were 0.5 fewer redundant queries per continuation and 10 percentage points fewer
premature writes. For the secondary strategy comparison, the pre-specified strict completion
criterion requires the lower confidence bound on the difference to exceed \textminus{}10 percentage
points. We report the model-specific and workflow-specific contrasts with their
intervals.

\subsubsection*{Repeated Queries and Replayed Visibility}

Across 144 paired comparisons, queries classified as redundant fall from 695 with the common
instructions to 491 with checked status. The task-level estimate is \textbf{\textminus{}1.42 queries
per continuation} (95\% CI [\textminus{}1.85, \textminus{}0.95], Holm-adjusted \emph{p} = 0.00020).
Strict completion rises from 19/144 to 35/144, a difference of \textbf{+11.1 percentage points}
(95\% CI [5.6, 16.7]).

Retail shows the clearest effect. Redundant queries fall from 222 to 73, equivalent to 3.10 fewer
per continuation (95\% CI [1.85, 4.25] fewer). The task-level mean falls for 10 of the 12 orders.
Shared catalogs connect the orders into five groups. The estimated reduction remains between 2.75
and 3.33 queries per continuation when we drop each connected group in turn. Evidence coverage is
46/48 with the common instructions and 48/48 with checked status. Strict completion is 19/48 and
34/48, respectively. The aggregate number of redundant queries after both required catalogs had been
acquired falls from 181 to 73.

Replaying the inputs recovers 687 visible repeats with the common instructions and 485 with checked
status (\textbf{\textminus{}1.40} per continuation, 95\% CI [\textminus{}1.84, \textminus{}0.94]).
The 14 excluded repeats concern auxiliary telecom results removed from the visible input, eight in
the control and six with checked status. Requiring the matching read to occur within the current
write epoch gives \textbf{\textminus{}1.44} (95\% CI [\textminus{}1.89, \textminus{}0.97]). The
retail counts are identical under both stricter definitions. Weighting and resampling the five
retail catalog groups equally gives \textbf{\textminus{}2.70} visible repeats (95\% CI
[\textminus{}3.55, \textminus{}1.69]) per continuation.

\subsection{Airline Replication and Shared Reuse Rule}

\subsubsection*{Paired Histories and Prompt Conditions}

We construct 16 new round-trip rescheduling requests from the public \tautwobench{} v0.1.3 airline
simulator. We sample reservations outside the published airline tasks and require distinct simulated
customers, reservations, and unordered airport pairs. Each case asks for the earliest direct flight
on each of two confirmed dates with sufficient seats in the confirmed cabin. The model must query
the outbound and return offers separately, update both legs in one action, and explicitly finish.
The cases use the benchmark's tools and database evaluator. Before model execution we verify the
reference update with the native evaluator and confirm that omitting either leg's search fails
strict scoring even when the database reaches the
target.\footnote{\href{https://github.com/sierra-research/tau2-bench/tree/v0.1.3/data/tau2/domains/airline}{Pinned
airline source}.}

We cross compaction with a prose cue that names only the searches already completed and their offer
versions. Compacted runs move the first result into retained evidence at the fork and compact the
subsequent tool tail at the same 800-token threshold as the main experiment. Full-history runs keep
the initial tool event and all later tool events in chronological order. Along the reference path,
all four arms expose the same native offers, tools, and eight-call horizon. Within each history
condition, the cue and its empty control use the same 128-token progress allowance. Each task uses
one common scripted first search across the four treatments and both models. Eight tasks start with
the outbound search and eight with the return search. This yields 128 assigned continuations.

The two primary contrasts on redundant queries are the effect of the cue under compaction and the
difference between its effects under compaction and full history. We average the paired model
differences within task, report 95\% task-bootstrap intervals, and apply Holm correction to the two
task-level sign-flip tests. The full-history cue effect and differences in the first tool choice,
evidence coverage, terminal state, and strict completion are descriptive.

A second batch uses fresh continuations on the same 16 airline cases. Before a reservation update is
applied, both conditions see the same instruction in the progress slot. ``Reuse a successful flight
search already visible if it matches the confirmed leg and date. Query only missing required
searches.'' The augmented condition also lists the specific checks that have succeeded. Both history
policies, model snapshots, the eight-action horizon, and the 128-token allowance carry over. The
single prespecified primary contrast is the difference in total redundant queries per continuation
between the augmented rule and the rule alone. We average paired differences over histories and
models within each of the 16 cases and report a task-level bootstrap interval and a two-sided
sign-flip test. First-action choice and the distribution of repeats across stages are exploratory
analyses. Strict completion is descriptive.

Each batch assigns the cue within paired blocks. The first estimates its effect against an empty
progress slot, and the second estimates its effect when both arms receive the reuse rule. The rule
itself varies between batches. A joint test of the rule's effect or of its interaction with the cue
would require assigning both factors within the same experiment.

\subsubsection*{Comparison Against the Empty Slot}

All 128 airline continuations were scored. Under compaction, the cue reduces redundant searches by
\textbf{2.81 per continuation} (95\% CI [1.91, 3.75] fewer, Holm-adjusted \emph{p} = 0.00020). With
full history the cue reduces redundant searches by \textbf{3.78 per continuation} (95\% CI [2.94,
4.59] fewer). The signed interaction, the cue effect under compaction minus its effect under full
history, is \textbf{+0.97 searches} (95\% CI [0.25, 1.72], Holm-adjusted \emph{p} = 0.0323). The
larger pooled reduction is in full history. The model-specific interaction estimates point in
opposite directions, at +3.38 for Luna and \textminus{}1.44 for Haiku. Without the cue, the direct
compaction contrast is \textminus{}0.63 queries per continuation (95\% CI [\textminus{}1.47, 0.22]).

Every cued trajectory searches for the missing leg first and attempts the update. The descriptive
strict completion difference is +12.5 points under compaction and +37.5 with full history, where the
gain is concentrated in Luna. Appendix~\ref{app:airline-empty} gives the arm counts and intervals.

\subsubsection*{Comparison Under the Shared Reuse Rule}

\begin{figure*}[t]
  \centering
  \includegraphics[width=\textwidth]{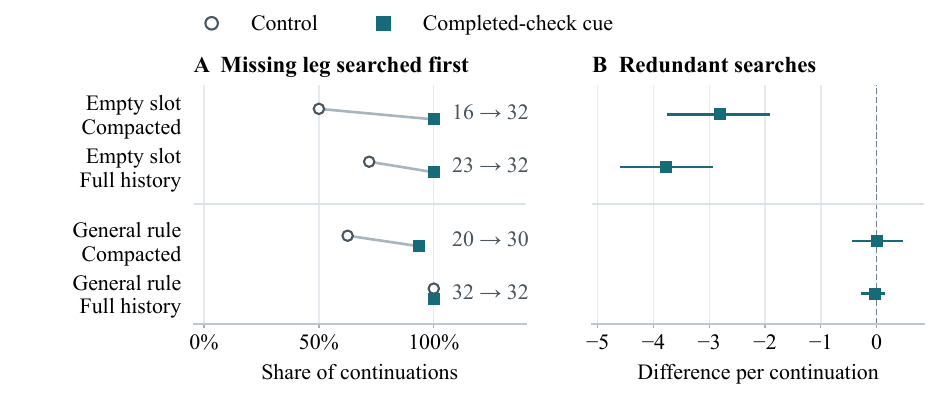}
  \caption{Rows show cue comparisons within two separately run batches on the same 16 airline cases,
  with 32 continuations per arm. The upper rows use an empty progress slot as the control. The lower
  rows give the same reuse rule to both arms. Panel A shows exploratory first-action counts and
  shares. Panel B shows paired changes in total redundant searches with 95\% task bootstrap intervals.
  Inference is within each batch.}
  \label{fig:airline-control-effects}
\end{figure*}

With the reuse rule in both conditions, the prespecified contrast on total redundant queries is
\textbf{\textminus{}0.02 per continuation} (95\% CI [\textminus{}0.28, 0.27], paired \emph{p} =
1.00). The interval spans modest savings and increases in the average across the tested models and
histories. The compacted arms each record 32 redundant queries. With full history, the rule alone
yields four and the augmented rule yields three. The strict completion counts pooled over both
histories are 42/64 in each condition, with a descriptive paired difference of 0.0 percentage points
(95\% CI [\textminus{}7.8, 7.8]). The four arms contribute 128 continuations on 16 underlying cases.
Table~\ref{tab:airline-reuse} gives the arm counts. Figure~\ref{fig:airline-control-effects}
compares the two batches.

\begin{table*}[t]
  \centering
  \begin{tabular}{@{}llrrrr@{}}
    \toprule
    History & Progress slot & \shortstack{Missing leg\\searched first} & \shortstack{Redundant\\queries}
            & \shortstack{Official\\target} & \shortstack{Strict\\completion} \\
    \midrule
    Compacted & Rule & 20/32 & 32 & 24/32 & 22/32 \\
    Compacted & Rule and completed cue & 30/32 & 32 & 22/32 & 21/32 \\
    Full & Rule & 32/32 & 4 & 20/32 & 20/32 \\
    Full & Rule and completed cue & 32/32 & 3 & 21/32 & 21/32 \\
    \bottomrule
  \end{tabular}
  \caption{Active comparison on the same airline cases. Both arms within each history condition
  receive the general reuse rule. The first-action counts are exploratory.}
  \label{tab:airline-reuse}
\end{table*}

In an exploratory comparison of the 32 compacted pairs, adding the cue changes the first action from
re-querying the first leg to searching for the missing leg in 11 pairs. One pair switches in the
opposite direction. The number of runs that search for the missing leg first rises from 20/32 to
30/32. With full tool history, both arms search for the missing leg first in all 32 runs.

The exploratory stage counts show how the same total accumulates in the two compacted arms. Adding
the cue changes redundant queries from 12 to 2 before both checks, from 11 to 25 after both checks
and before the first applied update, and from 9 to 5 after that update. In both conditions, 21/32
continuations attempt an update immediately after the second successful lookup. Compacted totals
fall from 14 to 3 for Luna and rise from 18 to 29 for Haiku. These counts describe the realized
trajectories. Earlier actions can change the opportunity to repeat a query later in the run.

\subsection{Same-Batch Retail Reuse Factorial}

\begin{table*}[t]
  \centering
  \begin{tabular}{@{}llrrrr@{}}
    \toprule
    Progress slot & \shortstack{Missing catalogue\\queried first} & \shortstack{Both\\checked} &
      \shortstack{Visible\\repeats} & \shortstack{Official\\target} & \shortstack{Strict\\completion} \\
    \midrule
    Empty & 57/72 & 70/72 & 110 & 63/72 & 63/72 \\
    Completed cue & 72/72 & 72/72 & 12 & 68/72 & 67/72 \\
    Reuse rule & 72/72 & 72/72 & 114 & 55/72 & 55/72 \\
    Reuse rule and completed cue & 72/72 & 72/72 & 10 & 69/72 & 69/72 \\
    \bottomrule
  \end{tabular}
  \caption{Retail factorial counts pooled over the two models. Each arm has 72 continuations. The
  paired effect estimates weight the 10 catalogue pairs equally.}
  \label{tab:retail-reuse}
\end{table*}

\subsubsection*{Tasks and Assigned Conditions}

We construct 18 confirmed two-item exchanges from delivered orders in the public \taubench{}
simulator. Each selected order and simulated customer is distinct and unused in the preceding retail
experiments. The cases draw on 20 previously unused catalogues arranged into 10 disjoint pairs. A
deterministic database screen finds orders with uniquely identifiable items and available
replacements. A maximum-cardinality matching chooses disjoint product pairs, preferring pairs with
more eligible customers. We keep reference-verified cases while using each simulated customer at
most once. The pair groups contain one to three orders. The same native tools and database evaluator
score the new requests. We verify that the reference write passes and that omitting either lookup
fails strict scoring. Only the fields needed for the exchange appear in the model's view of an
order.

Each order starts once from each successful catalogue read. For each starting state, both model
snapshots run all four conditions in randomized order. The design crosses the presence of a general
reuse rule with the presence of a completed-catalogue cue. Each arm uses the 800-token compaction
policy, an eight-action limit, and a 128-token progress slot. The rule and cue appear in that slot
before the exchange is applied. For example, in the combined arm the retained data include the full
result for product 6858788497, and the progress slot contains these sentences.

\begin{quote}
Reuse a successful catalogue lookup already visible if it matches the required product. Query only
missing required catalogues. The catalogue for product 6858788497 has already been verified (version
7f457377).
\end{quote}

The empty, rule-only, and cue-only slots contain the corresponding subsets of the example text, with
the same padding format. The primary outcome counts successful catalogue queries whose identical
result was visible immediately before the call. We prespecify what the cue adds under the shared
reuse rule and how this differs from the cue effect without the rule. We average paired differences
across orders, starting states, and models within each catalogue pair. We weight the 10 pairs
equally, report 95\% catalogue-pair bootstrap intervals, and apply Holm correction across the two
cluster-level sign-flip tests. We use half a query per continuation as a practical reference when
interpreting these intervals. Other simple effects, first actions, terminal outcomes, and
model-level contrasts are descriptive.

\subsubsection*{Paired Results}

All 288 assigned continuations were scored. Under the reuse rule, adding the completed cue reduces
visible catalogue repeats by \textbf{1.40 per continuation} (95\% CI [0.79, 2.08] fewer,
Holm-adjusted \emph{p} = 0.0039). Both groups query the missing catalogue on the first action in all
72 continuations. The estimated cue effect without the rule is \textminus{}1.24 (95\% CI
[\textminus{}2.17, \textminus{}0.65]). The prespecified interaction, the cue effect with the rule
minus the cue effect without it, is \textbf{\textminus{}0.16} (95\% CI [\textminus{}1.23, 1.17],
Holm-adjusted \emph{p} = 0.81). The estimate is close to zero on average, with an interval that
includes changes in both directions. Table~\ref{tab:retail-reuse} reports the arm counts.

The added cue under the rule reduces visible repeats in Haiku from 114 to 9, a pair-weighted
difference of \textminus{}2.83 per continuation (95\% CI [\textminus{}4.13, \textminus{}1.63]). Luna
records zero repeats with the rule and one with the combined prompt, a difference of +0.03 (95\% CI
[0.00, 0.08]). For Haiku, official and strict completion both rise from 19/36 to 33/36, and the
number reaching the action limit falls from 14 to zero. Luna reaches the official target and
completes strictly in all 36 continuations in both arms. The descriptive pooled strict completion
difference is +18.3 percentage points (95\% CI [5.4, 31.3]).

In Haiku's shared-rule comparison, all 123 visible repeats occur before a first write attempt. The
rule-only arm produces 114 repeats, versus 56 in Haiku's empty-slot arm. In one paired case, both
rule conditions fetch the missing catalogue first. The rule-only run queries existing catalogues
seven more times and reaches the limit. With the cue, the run rechecks once, submits the correct
exchange, and finishes.

\section{Reproducibility}
\label{app:reproducibility}

The corpus contains 1,948 continuations and 9,778 model requests, including 28 development
continuations. The retrospective analysis uses the 1,920 formal continuations and counts each
telecom trace once. The script reads the frozen assignments, saved tool events, and native scores,
and checks its first-write and terminal counts against the original reports. Extract the companion
code and data archives into the same directory and run the command below.

\begin{flushleft}
\ttfamily
python3 -B \textbackslash{}\\
\quad\nolinkurl{scripts/analyze_write_decisions.py} \textbackslash{}\\
\quad--check
\end{flushleft}

Separate offline commands reproduce the original factorial summaries, replay native tool actions and
outcomes, and reconstruct which observations were visible when a read repeated. Request and receipt
reconciliation uses the internal spending ledger.

The companion \nolinkurl{README.md} gives setup and replay commands. \nolinkurl{evidence-index.md}
maps manuscript sections to the corresponding scripts, frozen plans, analysis files, and saved
trajectories.

\end{document}